\documentclass[letterpaper, 10pt, conference]{ieeeconf} 
\IEEEoverridecommandlockouts
\usepackage{times}
\usepackage{graphicx}
\graphicspath{{figures/}}
\usepackage{amsmath}
\usepackage{amssymb}
\usepackage{booktabs}
\usepackage{multirow}
\usepackage{subcaption}
\usepackage{cite}
\usepackage[hyphens]{url}
\usepackage{xcolor}
\usepackage{colortbl}
\definecolor{intelxrow}{RGB}{217,255,179}
\makeatletter
\newcommand{\fullrow}[2]{\makebox[0pt][l]{\color{#1}\rule[\dimexpr0.8pt-\dp\@arstrutbox\relax]{#2}{\dimexpr\ht\@arstrutbox+\dp\@arstrutbox\relax}}}
\newcommand{\methodrow}[1]{\omit&\multispan{#1}{\color{intelxrow}\leaders\hrule height\dimexpr\ht\@arstrutbox+\dp\@arstrutbox\relax\hfill\kern\z@}\cr
  \noalign{\vskip-\dimexpr\ht\@arstrutbox+\dp\@arstrutbox-0.9pt\relax}}
\makeatother
\usepackage[protrusion=false]{microtype}

\usepackage{xspace}
\usepackage{makecell}
\usepackage{siunitx}
\usepackage{stfloats}
\usepackage{flafter}

\usepackage{caption}
\usepackage{titlesec}
\titlespacing{\section}{0pt}{1.6ex}{0.9ex}
\titlespacing{\subsection}{0pt}{0.7ex}{0.4ex}

\renewcommand{\thetable}{\arabic{table}}
\usepackage{flushend}
\usepackage{algorithmic}
\usepackage{algorithm}
\makeatletter
\let\NAT@parse\undefined
\makeatother
\usepackage[bookmarks=false]{hyperref}
\definecolor{linkpink}{rgb}{0.78,0.09,0.44}
\hypersetup{
  pdftitle={IntelX: Autonomous Indoor Exploration via Local Coverage Gain Prediction and Structure-Aware Planning},
  pdfauthor={Saurav Dosi, Itay Kadosh, Yu Xiang},
  colorlinks=true,
  linkcolor=linkpink,
  citecolor=linkpink,
  urlcolor=linkpink
}

\DeclareMathOperator*{\argmin}{arg\,min}

\definecolor{ixIntel}{HTML}{6E2BD9}
\definecolor{ixX}{HTML}{D55E00}
\newcommand{\ixname}{\textcolor{ixIntel}{Intel}\textcolor{ixX}{X}}
\newcommand{\methodname}{\texorpdfstring{\ixname}{IntelX}\xspace}
\usepackage{pifont}
\newcommand{\mailicon}{\ding{41}}

\newcommand{\etal}{\textit{et al.}}

\title{\LARGE \bf
\methodname: Autonomous Indoor Exploration via Local Coverage \\ Gain Prediction and Structure-Aware Planning
}

\author{
  Saurav Dosi$^{1,2,\text{\footnotesize\mailicon}}$, \quad Itay Kadosh$^{3}$, \quad Yu Xiang$^{1}$ \\[2pt]
  \normalsize $^{1}$The University of Texas at Dallas \quad
  $^{2}$Cornell University \quad $^{3}$University of Florida%
  \thanks{\raggedright \mailicon\ Correspondence to: \texttt{saurav.dosi@utdallas.edu}\newline
          This work has been submitted to the IEEE for possible publication.
          Copyright may be transferred without notice, after which this
          version may no longer be accessible.}%
  \\ Project page: \href{https://irvlutd.github.io/IntelX/}{\nolinkurl{irvlutd.github.io/IntelX}}%
}

\IEEEaftertitletext{%
  \vspace{-1.2em}%
  \centering%
  \includegraphics[width=\textwidth, trim=0 36 0 12.2, clip]{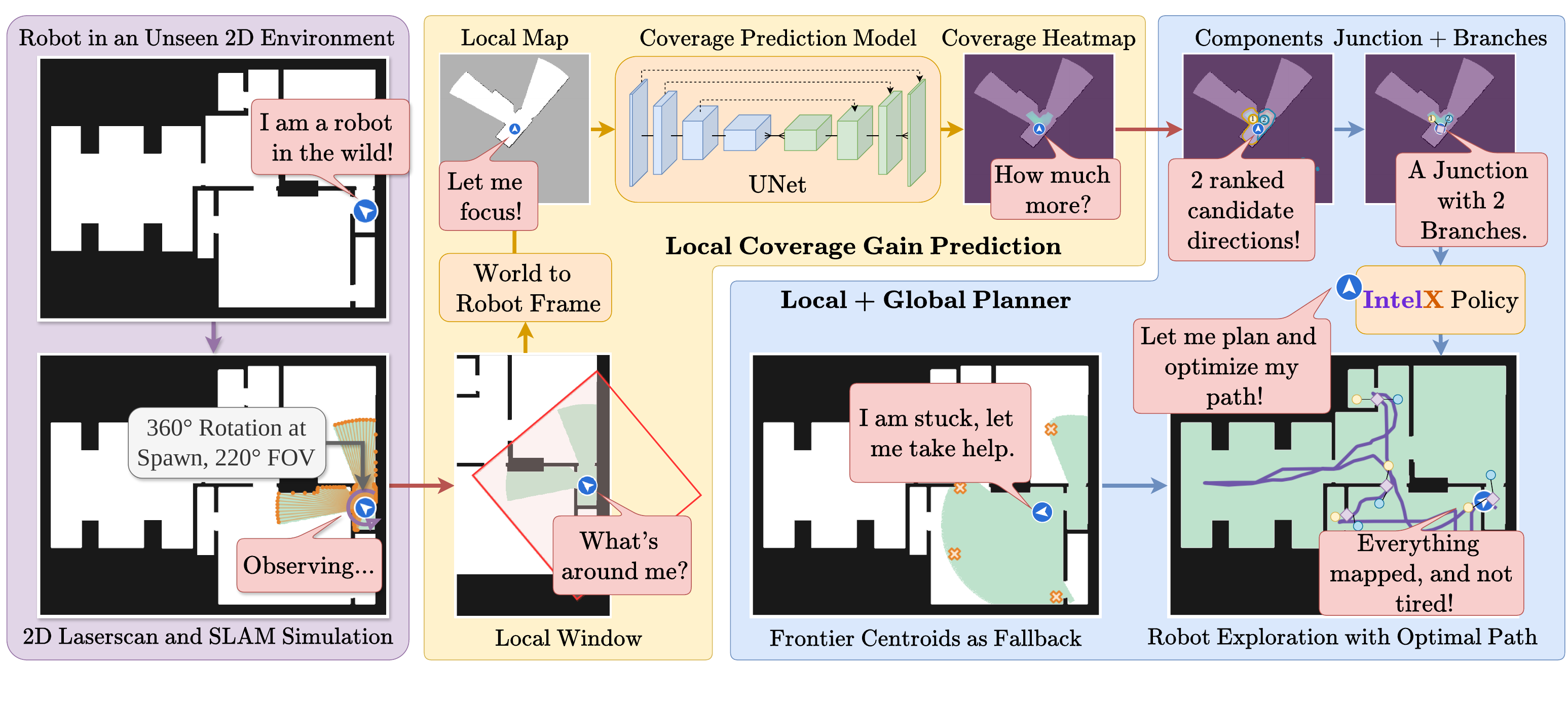}%
  \captionsetup{hypcap=false}\captionof{figure}{Overview of \methodname: the simulation, the local
    coverage gain prediction module, and the local and global planners.}%
  \label{fig:overview}%
  \vspace{0.8em}%
}

\begin{document}

\maketitle

\thispagestyle{empty}
\pagestyle{empty}

\begin{abstract}
Autonomous exploration requires a robot to decide where to move next based on
what it has observed so far. Classical frontier methods only use the
geometry of the occupancy grid and commit to targets that yield little
new coverage at the cost of longer traversal. Recent learned methods
instead complete the unseen map with a generative model, which
synthesizes geometry the planner never consumes and risks hallucinating
structure. In this paper, we show that exploration needs only an
estimate of how much new area a candidate goal would reveal. We propose
\methodname, a framework that learns this estimate with a single
lightweight U-Net, regressing coverage gain densely over a robot-frame
occupancy image under supervision from a simulation oracle that measures
the coverage actually obtained from every reachable nearby goal. The
network returns the field over a 20~m window in 8.1~ms, and because its
input is an occupancy image it can potentially adapt to other sensor
configurations. We show that the same field also exposes topological
structure, with junctions appearing as multi-peaked angular mass. The
\methodname planner commits to their branches weakest-first, clearing
terminating branches before corridors that stay reachable later. Our
experiments on three held-out floor-plans and three out-of-distribution
corpora show that \methodname reaches the 99\% coverage target over paths up to 20\% shorter than the closest baselines on the held-out and out-of-distribution maps, achieving the highest area covered per meter and per second on the two larger floor-plans and all three corpora.
The code, video and live demo are available at \url{https://irvlutd.github.io/IntelX/}.
\end{abstract}

\vspace{0pt}

\section{Introduction}
\label{sec:intro}

Autonomous exploration underpins search and rescue, service robotics, and infrastructure
inspection~\cite{burgard2005coordinated,galceran2013coverage}, yet
frontier-based methods~\cite{yamauchi1997frontier} still backtrack,
enter dead ends, and spend travel on low-information frontiers because
the valuable regions lie beyond the sensor
footprint~\cite{mapex2025icra}.

Learning-based work addresses this by predicting unmapped
structure~\cite{mapex2025icra,occupancypred2022arxiv,scenesense2025} or
by learning policies
end-to-end~\cite{dare2025icra,hdplanner2025ral,mapexrl2025icar,cao2023ariadne}.
Both answer different questions. Map completion asks \emph{what does
the unseen space look like}, then plans against the answer, which is
harder than exploration requires: synthesizing unseen geometry demands a
generative model, and with it the parameter count, training data and
inference latency that such a model entails, none of which the planner consumes.
End-to-end policies ask \emph{where should I go} but fold perception and
strategy into one network that needs interaction data and gives no
account of its decisions.
\methodname asks a third: \emph{how much new space would I gain by
standing there}. That field is a supervised regression target with a
simulation oracle, needs no generative model of unseen geometry, and is
directly actionable.

It also permits an asymmetric architecture. Local decisions are learned,
since the value of a nearby goal turns on geometry too subtle to
hand-design; global ones are not, since indoor structure is discrete and
legible, and committing to the right branch at a junction outweighs any
local frontier heuristic. Junctions are read off the same field as
multi-peaked angular structure and managed with explicit memory rather
than a second network, giving one supervised objective, inspectable
global reasoning, and real-time perception (Fig.~\ref{fig:overview}).

Our contributions are:
\begin{enumerate}
  \item \textbf{The \methodname Dataset:} $10^6$ occupancy views paired
        with the coverage gain that a simulation oracle measures from every
        reachable nearby goal, over 18 floor-plans sampled by complexity. The sensor's range, field of view and beam count are configurable, so the same pipeline can generate data for other sensors.
  \item \textbf{An adaptable coverage gain predictor:} A lightweight U-Net
        that maps one robot-frame occupancy image to a dense gain field, with a potential extension to multiple sensor configurations. Its
        fast inference allows local path corrections at short intervals,
        refining the path as new observations arrive.
  \item \textbf{A planner built on prediction:} A simplified
        representation of the explored map, formed by the coverage gain
        field and the critical junctions read from it, and a planner that
        uses both to minimize backtracking.
\end{enumerate}

\section{Related Work}
\label{sec:related}

\subsection{Classical Exploration Methods}
Yamauchi's frontier-based
exploration~\cite{yamauchi1997frontier} directs the robot to boundaries
between known and unknown space and remains widely used due to its
simplicity and reliability.
Later work replaced the nearest-frontier rule with explicit utility
models: coordinated frontier assignment across multiple
robots~\cite{burgard2005coordinated}, expected information gain computed
over the posterior
map~\cite{bourgault2002informationgain,stachniss2005infogain}, and
randomized sensor placement chosen for guaranteed
visibility~\cite{gonzalezbanos2002nbv}.

These ideas extend to 3D at substantially higher computational cost.
All of them reason only over the observed map and therefore cannot
anticipate structure lying beyond the current sensor footprint.

\subsection{Map Prediction for Exploration}
An earlier line of work completes the unobserved portion of the map and
plans against that completion.
Shrestha \etal~\cite{learnedmappred2019icra} predict unknown regions from
partial observations and Ericson and
Jensfelt~\cite{ericson2024beyondfrontier} place unseen walls beyond the
frontier from floor-plan priors, while UPEN~\cite{occupancypred2022arxiv}
plans over an ensemble of occupancy predictors, driven by uncertainty
rather than a point estimate.
MapEx~\cite{mapex2025icra} generates probabilistic global map completions
via an inpainting network, then uses raycasting to form an information-gain
metric over predicted maps.
SceneSense~\cite{scenesense2025} uses a diffusion model to predict 3D
occupancy and fuses predictions into a running map on-robot.
CogniPlan~\cite{cogniplan2025corl} samples several plausible layouts from a
conditional inpainting model and reasons over all of them with a
graph-attention planner.
Map Prediction with Generative Entropy~\cite{multiagentmappred2025}
applies latent diffusion inpainting in a multi-agent setting, prioritizing
tasks in high-uncertainty predicted regions.
Our approach differs. Rather than predicting the geometric structure of
unseen space, we predict the coverage utility of candidate goals
directly from the current observation, which is a simpler and
faster-to-infer regression target.

\subsection{Learning-Based Exploration Policies}
A parallel line of work learns the exploration policy itself.
Active Neural SLAM~\cite{chaplot2020neuralslam} trains a hierarchical
policy over a learned map representation, and Occupancy
Anticipation~\cite{ramakrishnan2020occanticipation} extends it by
predicting occupancy just beyond the sensor field of view.
ARiADNE~\cite{cao2023ariadne} and its large-scale
successor~\cite{deeprllargescale2024} apply attention over a graph of
candidate viewpoints to obtain non-myopic decisions.
HDPlanner~\cite{hdplanner2025ral} employs hierarchical attention-based
networks to decompose long-horizon exploration into beacon selection and
waypoint planning, reducing travel distance by up to 35.7\% against
exploration benchmarks.
DARE~\cite{dare2025icra} trains a diffusion policy on expert demonstrations
to generate full exploration paths over a graph representation.
MapExRL~\cite{mapexrl2025icar} combines global map predictions with
reinforcement learning for long-horizon frontier decisions.
FrontierNet~\cite{frontiernet2025ral} detects and scores frontiers from
RGB images, bypassing 3D map construction entirely.
Unlike RL policies, \methodname uses supervised regression and a
deterministic planning module, making it interpretable, data-efficient,
and straightforward to extend.

\subsection{Topological and Junction-Based Planning}
Place graphs have long supported navigation~\cite{kuipers2000ssh}, and
recent work detects structure at a coarser scale~\cite{neuroexplorer2024iros}
or reasons about bottlenecks with vision-language
models~\cite{vlmexploration2025iros}. \methodname reads junctions from the
coverage field itself, needing no topological map, room segmentation or
language model.

\section{The \methodname Dataset}
\label{sec:dataset}

\begin{figure*}[!t]
  \centering
  \includegraphics[width=\textwidth]{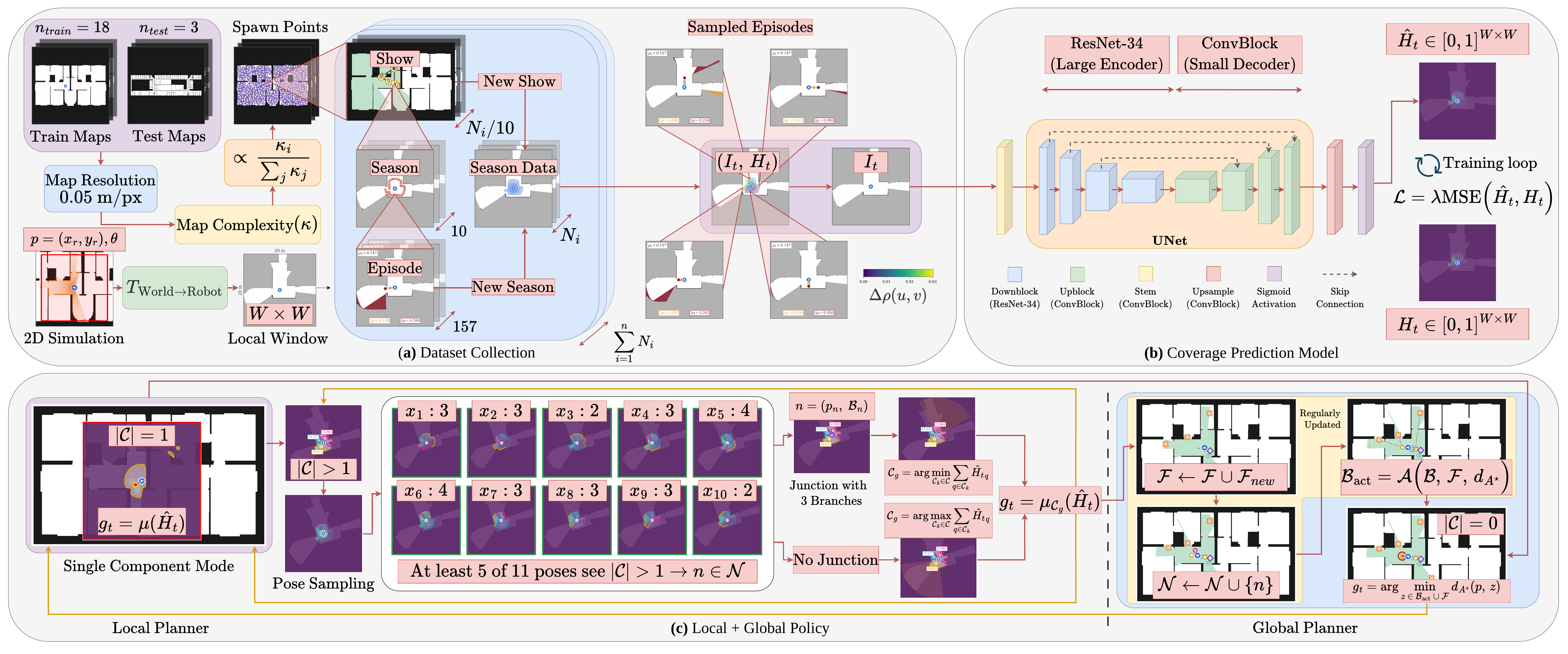}
  \caption{\textbf{\methodname Architecture.} End to end: (a) dataset
           collection, (b) the coverage predictor, (c) the local and global
           planners built on it.}
  \label{fig:system}
\end{figure*}

\begin{table}[!t]
  \centering
  \vspace{4.7pt}%
  \caption{Per-map sample allocation in proportion to the complexity
           score $\kappa$ of Eq.~\eqref{eq:complexity}.}
  \label{tab:maps}
  \footnotesize
  \setlength{\tabcolsep}{0pt}
  \begin{tabular*}{\columnwidth}{@{\extracolsep{\fill}}lrrrrr@{}}
    \toprule
    Map & Rooms & Area & $\kappa$ & Shows & Seasons \\
    &       & (m$^2$) &   &       & \\
    \midrule
    Small House AWS~\cite{awssmallhouse} & 3 & 153 & 55 & 133 & 1{,}327 \\
    Small Lounge 1 & 8 & 691 & 346 & 840 & 8{,}402 \\
    Small Lounge 2 & 6 & 940 & 399 & 969 & 9{,}693 \\
    Small Office 1 & 13 & 670 & 421 & 1{,}025 & 10{,}250 \\
    Corridor 1 & 19 & 1{,}128 & 783 & 1{,}904 & 19{,}039 \\
    Small Office 2 & 21 & 1{,}517 & 1{,}061 & 2{,}580 & 25{,}801 \\
    Medium Office 3 & 28 & 1{,}339 & 1{,}063 & 2{,}585 & 25{,}848 \\
    Atrium 1 & 19 & 1{,}971 & 1{,}296 & 3{,}152 & 31{,}519 \\
    Medium Office 5 & 27 & 1{,}978 & 1{,}482 & 3{,}605 & 36{,}051 \\
    Medium Office 2 & 33 & 2{,}132 & 1{,}706 & 4{,}148 & 41{,}481 \\
    Medium Office 1 & 29 & 3{,}634 & 2{,}662 & 6{,}474 & 64{,}738 \\
    Large Office 6 & 46 & 3{,}219 & 2{,}776 & 6{,}751 & 67{,}509 \\
    Large Office 3 & 51 & 3{,}349 & 2{,}978 & 7{,}241 & 72{,}408 \\
    Large Office 5 & 56 & 3{,}564 & 3{,}249 & 7{,}900 & 78{,}998 \\
    Large Office 2 & 82 & 4{,}407 & 4{,}445 & 10{,}810 & 108{,}102 \\
    Medium Office 4 & 47 & 5{,}482 & 4{,}568 & 11{,}109 & 111{,}094 \\
    Large Office 1 & 70 & 5{,}540 & 5{,}206 & 12{,}659 & 126{,}593 \\
    Large Office 4 & 99 & 6{,}441 & 6{,}627 & 16{,}115 & 161{,}147 \\
    \cmidrule{1-6}
    \fullrow{intelxrow}{\columnwidth}%
    \textbf{Total} & & & & \textbf{100{,}000} & \textbf{1{,}000{,}000} \\[-0.8pt]
    \bottomrule
  \end{tabular*}
\end{table}

\subsection{Simulation Environment}
Fig.~\ref{fig:system} shows the pipeline end to end. We develop a custom 2D simulator supporting PGM-format occupancy maps
with the following configuration:
\begin{itemize}
  \item Ray-cast laser scanning ($N_b = 662$ beams, $r_{\max} = 10$~m,
        FOV $= 220^\circ$).
  \item Kinematic motion (step length $\delta_s = 0.1$~m, angular velocity
        $\omega = \pi$~rad/s, time step $\Delta t = 0.1$~s, robot radius
        0.35~m).
  \item A map-sealing step that turns every unknown cell not adjacent to
        free space into an obstacle, so no map leaks into open unknown space.
  \item Resolution $\gamma = 0.05$~m/px; sensor window $W = 400$~px
        ($20 \times 20$~m).
\end{itemize}

\subsection{Data Collection}

\textbf{Shows, seasons, episodes:}
A \emph{show} is one traversal from a sampled spawn, comprising $S = 10$
\emph{seasons} under one persistent explored mask. Each season yields one
training sample: pose and mask are frozen and every subsequent quantity
is relative to that origin. An \emph{episode} replays one trajectory from
the frozen state toward a single goal, independent of the other 156.
Successive origins are drawn from explored free space in a
2.5--10~m annulus about the previous, so a show walks outward while
coverage accumulates.

\textbf{Goal ring sampling:}
At each season origin we cast
$\lfloor 2\pi r_{\text{inner}} \nu \rfloor = 157$ rays
($r_{\text{inner}} = 2.5$~m, $\nu = 10$ goals per meter) and walk each
inward, accepting the outermost pixel that is explored, lies in the
robot's connected free component, clears obstacles and the frontier by
the robot clearance, and has line of sight from the origin. Goals are
therefore always inside verified free space and not on a frontier.

\textbf{Heatmap construction:}
Each accepted goal spawns one episode from the frozen state. Poses
project analytically into the origin frame and the coverage gain $\Delta\rho$ of Eq.~\eqref{eq:gain} is recorded at
every traversed pixel on the straight-line path from the local origin pose to the episode goal. A season yields a $400 \times 400$ map of non-zero radial
traces, paired with its origin image.

\textbf{Parallel collection:}
We use up to 720 concurrent simulators across three nested levels of process
parallelism. Spawn points are drawn by seeded rejection sampling at least 0.35~m, the robot radius, from any obstacle.

\subsection{Map Pre-processing and Sample Allocation}
\label{sec:map_preprocessing}

\textbf{Source maps:}
We use indoor environments from KTH vector floor-plans~\cite{aydemir2012kth} rasterized
to occupancy PGMs. One very small house, the AWS RoboMaker small house~\cite{awssmallhouse}, extends the range of floor-plan sizes downward. Native scale varies from 0.003 to 0.028~m/px, so a
fixed 20~m window would span one room in one map and a building in
another. After a manual inspection, each map is assigned a \emph{standardized resolution}
$\gamma = 0.05$~m/px consistent with the robot's
0.35~m radius and 10~m range, a suitable scale factor, then
sealed, and its free space extracted by connected components
(Table~\ref{tab:maps}).

\textbf{Sample allocation:}
Uniform sampling would overrepresent small apartments and starve the
large offices that carry the junction structure. The budget is allocated
across 18 floor-plans of 153 to 6441~m$^2$ in proportion to a
complexity score $\kappa$ balancing room count $n_r$ against explorable
area $A$:
\begin{equation}
  \kappa = \alpha \, \bigl(n_r \ln (A + 1)\bigr)
    + (1 - \alpha) \, \bigl(A \ln (n_r + 1)\bigr),
  \label{eq:complexity}
\end{equation}
with $\alpha = 0.8$. Area in m$^2$ is two orders of magnitude larger
than a room count, so the second term dominates. The room term
contributes 10.4\% of total complexity across the 18 maps (range
7.1--22.2\%), making the allocation area-driven with a room-count
correction. Map $i$ receives
$N_i = 10^6 \, \kappa_i / \sum_j \kappa_j$ samples
and $N_i / 10$ shows, spanning $1{,}327$ to $161{,}147$ samples. A show
ending early for want of a valid season origin writes fewer samples.

\section{Coverage Gain Prediction Model}
\label{sec:model}

\subsection{Problem Formulation}
Given the robot's current local scan image $I_t \in \{0, 127, 255\}^{W \times W}$ (obstacle, unobserved, observed free), we learn a mapping
$f_\theta : I_t \mapsto \hat{H}_t$ at time $t$ that predicts the
expected coverage gain
\begin{equation}
  \Delta\rho(u,v) = \rho(p_{t+1}(u,v)) - \rho(p_t)
  \label{eq:gain}
\end{equation}
for each pixel $q = (u,v)$, where $\rho(p)$ is the coverage of
Eq.~\eqref{eq:coverage} once the robot has reached position $p$, $p_t$ is its
current position and $p_{t+1}(u,v)$ the position of pixel $(u,v)$. The
ground-truth field $H_t$ collects these values over the window, and
$\hat{H}_t$ is the network's estimate of it. Writing $F = \{c : M_c = 255\}$
for the free cells of the ground-truth map $M$ and $E_t$ for the explored
mask at time $t$, the total coverage is
\begin{equation}
  \rho_t = \frac{|E_t \cap F|}{|F|}.
  \label{eq:coverage}
\end{equation}
Ground-truth heatmaps are obtained during data collection by simulating
the robot navigating to each candidate goal and recording the resulting
$\Delta\rho$ at its pixel location (Sec.~\ref{sec:dataset}).

\begin{figure}[!t]
  \centering
  \includegraphics[width=\columnwidth]{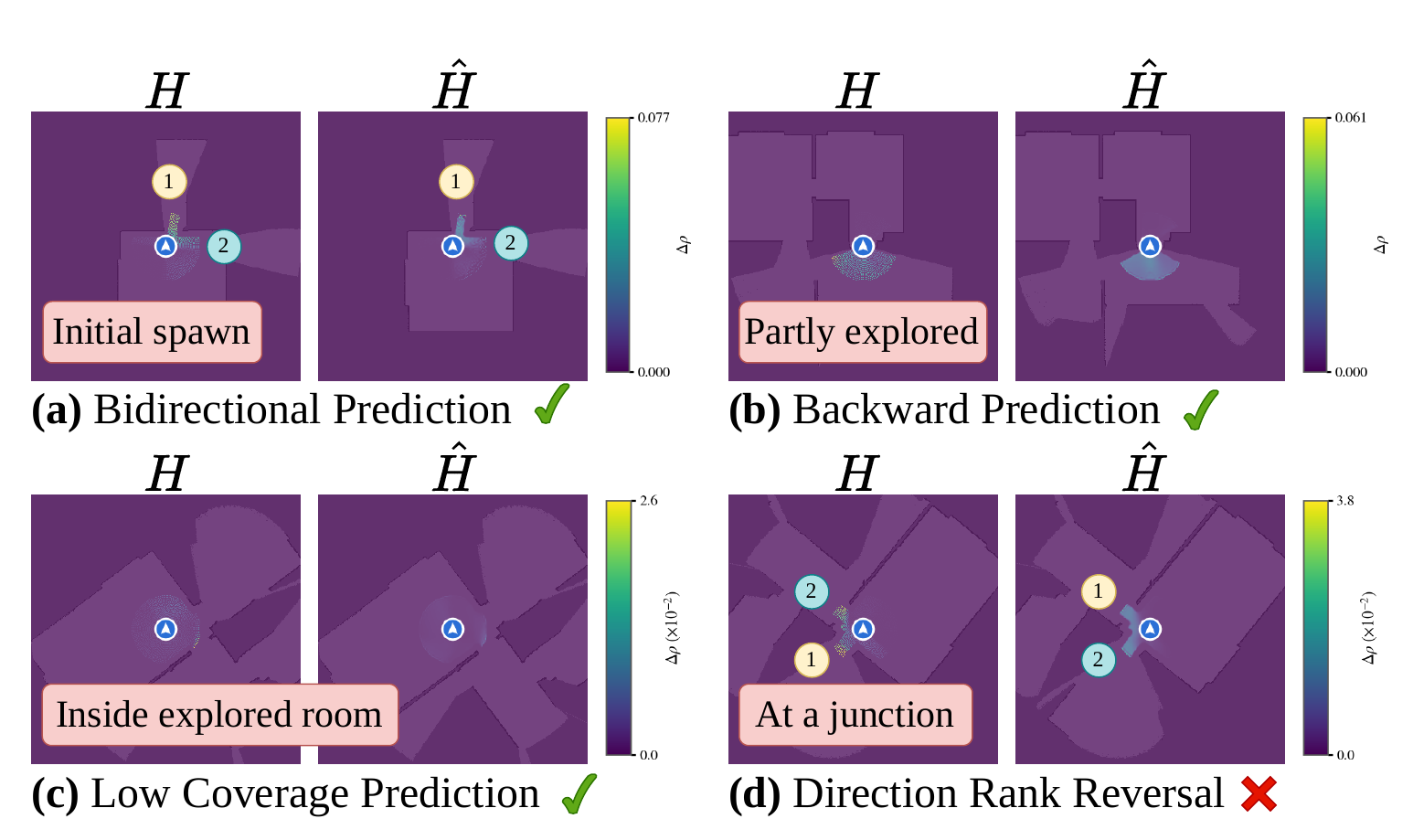}
  \caption{Predicted $\hat{H}_t$ against ground truth $H_t$, each on its own scale.
           (a)--(c) correct, (d) ranking reversed.}
  \label{fig:predictions}
\end{figure}

\subsection{Network Architecture}
We implement a U-Net~\cite{unet2015ronneberger} with a
ResNet-34~\cite{resnet2016he} encoder at depth 5.
The encoder is adapted for single-channel input by replacing the first
$7 \times 7$ convolution, and is trained from scratch.
Four decoder stages with output widths $[256, 128, 64, 32]$ apply
bilinear upsampling with concatenated skip connections, followed by a
$1 \times 1$ convolution to a single channel.
The deepest feature map is $13 \times 13$ and each decoder stage
resamples to its skip tensor's resolution before concatenation.
A final $2\times$ bilinear upsampling restores $W \times W$, and a
sigmoid constrains outputs to $[0,1]$.
DenseNet-121 and ResNet-18 variants with fewer parameters are also evaluated.

\begin{table}[!htb]
  \centering
  \vspace{5pt}%
  \caption{Prediction quality on the 3 test maps, masked to the non-zero
           target. $\varepsilon_{\text{pk}}$: error of the field maximum.
           $\alpha_{30}$: peaks matching within $30^\circ$.
           $^{\dagger}$Predicts zero everywhere.}
  \label{tab:prediction}
  \footnotesize
  \setlength{\tabcolsep}{0pt}
  \renewcommand{\arraystretch}{1.05}
  \begin{tabular*}{\columnwidth}{@{\extracolsep{\fill}}lrrrrrr@{}}
    \toprule
    Model & \thead{Params} & \thead{MAE\\$\times 10^{3}$ $\downarrow$}
      & \thead{$R^2$\\$\uparrow$}
      & \thead{$\varepsilon_{\text{pk}}$\\{}[m] $\downarrow$}
      & \thead{$\alpha_{30}$\\{}[\%] $\uparrow$}
      & \thead{Time\\{}[ms] $\downarrow$} \\
    \midrule
    All-zero$^{\dagger}$ & --    & 5.98 & $-$0.22 & --   & --   & --   \\
    DenseNet-121         & 13.6M & 5.95 & 0.14    & 9.27 & 20.1 & 24.9 \\
    ResNet-18            & 14.3M & 5.80 & 0.22    & 9.22 & 25.5 & \textbf{5.6}  \\
    \fullrow{intelxrow}{\columnwidth}%
    \textbf{\methodname} & 24.4M & \textbf{3.62} & \textbf{0.44}
      & \textbf{1.38} & \textbf{66.3} & 8.1 \\[-0.8pt]
    \bottomrule
  \end{tabular*}
  \vspace{-5pt}%
\end{table}
\subsection{Training}
\label{sec:training}

\textbf{Loss function:}
Training uses a \emph{scaled MSE loss}:
\begin{equation}
  \mathcal{L} = \frac{\lambda}{W^2}
    \sum_{q} \bigl(\hat{H}_{tq} - H_{tq}\bigr)^2,
  \qquad \lambda = 10^{8}
  \label{eq:loss}
\end{equation}
Coverage gain values are small, typically $10^{-4}$ to $10^{-2}$. AdamW normalizes
updates by the gradient's second moment, so a constant factor does not
alter the optimization geometry. $\lambda$ lifts gradients clear of the
FP16 denormal range before the dynamic loss scaler applies, and makes
reported losses $10^{8}$ times the underlying MSE.

\textbf{Configuration:}
AdamW~\cite{loshchilov2019adamw} (learning rate $10^{-3}$, weight decay
$10^{-4}$) with ReduceLROnPlateau on validation $R^2$, for 32 epochs at
batch size 32 in FP16, on a single NVIDIA RTX~6000 Ada Generation used
for both training and inference. The 95/5 split is drawn at the sample
level, so seasons from one show may fall on either side and validation
$R^2$ measures interpolation within the training maps; held-out
performance is reported only on the evaluation maps of
Sec.~\ref{sec:experiments}. We use the checkpoint with best validation $R^2$.

\section{Local Planner}
\label{sec:local_planner}

\begin{figure}[!t]
  \centering
  \includegraphics[width=\columnwidth]{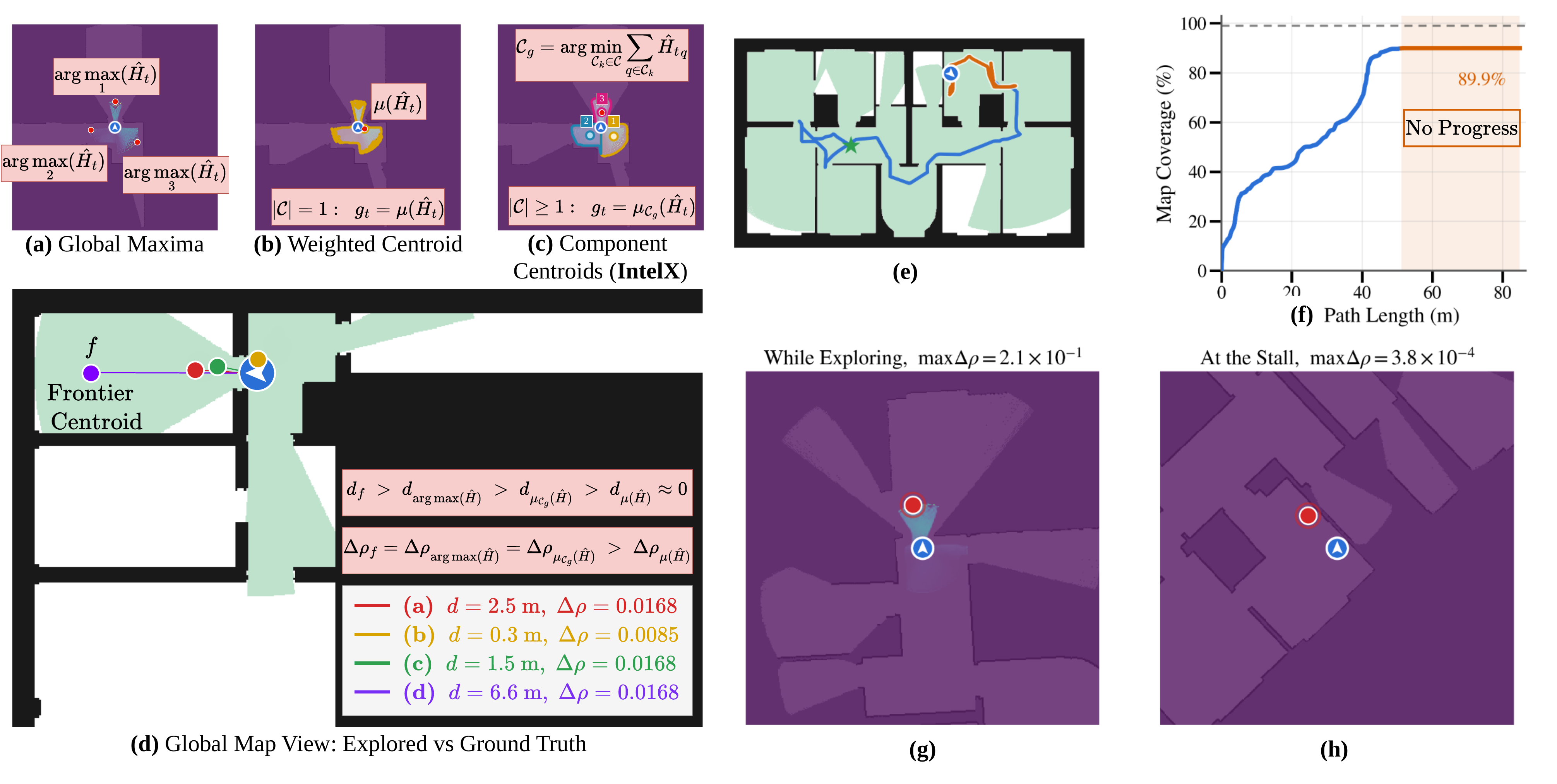}
  \caption{\textbf{Local planner ablation.} (a)--(d) four goals at
           one junction; $\mu_{\mathcal{C}_g}$ matches the best gain at the
           shortest distance. (e)--(h) the local planner alone stalls at
           89.9\%.}
  \label{fig:goalrule}
\end{figure}

We develop a local planner $\Gamma$ to harness our coverage gain prediction model.
Let $\Phi(M, E_t, x)$ be the local window rendered at pose
$x = (p, \theta)$, with center $o = (W/2, W/2)$. A window pixel $q$ maps
back to the world through
\begin{equation}
  \Phi^{-1}(q \mid x) = p + R(\psi)\,(q - o),
  \qquad \psi = \tfrac{\pi}{2} - \theta,
  \label{eq:window}
\end{equation}
with $R(\psi)$ the planar rotation by $\psi$, and let
$T_{\text{World}\rightarrow\text{Robot}}$ be the forward map. The same $\psi$ defines the
forward render, so the robot is always image-up and the window is
heading-invariant.
Fig.~\ref{fig:predictions} shows what the predictor supplies: directional
structure survives across exploration states, including gain behind the
robot and its near-absence once the surroundings are known, though the
ordering between two directions may be incorrect.

\subsection{Angular Components}
\label{sec:components}
The field is min-max normalized and smoothed ($\sigma = 2.0$), and its
top 4\% of pixels form the mask $\mathcal{S}$. The mass of $\mathcal{S}$
is accumulated into a 72-bin histogram indexed by the bearing
$\varphi(u,v) = \mathrm{atan2}(v - W/2,\, u - W/2)$ of each pixel from the window
center, then normalized by its maximum and smoothed circularly.
Peaks of at least 0.1 that lie at least $25^\circ$ apart give the
candidate directions $\Pi = \{\varphi_k\}$, of which the four strongest are kept; two or
more mark a junction candidate.

Each pixel of $\mathcal{S}$ is assigned to its nearest peak rather than
partitioned by spatial connectivity by using
\begin{equation}
  \begin{aligned}
    k^\star(u,v) &= \arg \min_k \bigl|\varphi(u,v) - \varphi_k\bigr|_{2\pi}, \\
    \mathcal{C}_k &= \{(u,v) \in \mathcal{S} : k^\star(u,v) = k\},
  \end{aligned}
  \label{eq:assign}
\end{equation}
with $|\cdot|_{2\pi}$ the angular difference wrapped to $[0, \pi]$, an angular
Voronoi partition, so two lobes bridged by a thin ridge of
predicted coverage still separate provided their peaks do. A component survives three
gates: an area of at least $a_{\min} = 10$~px, a peak of at least
$\tau_{\mathrm{rel}} = 0.25$ on the min-max normalized field, and a
fraction $m_{\mathrm{cov}} = 0.1$ of its own pixels above
$\tau_c = 5 \times 10^{-4}$. These reject specks, lobes weak relative to
the strongest, and lobes broad but everywhere near zero. Each survivor
gives one \emph{exploration branch},
\begin{equation}
  \mu_k = \frac{\sum_{q \in \mathcal{C}_k} \hat{H}_{tq} \, q}
                {\sum_{q \in \mathcal{C}_k} \hat{H}_{tq}},
  \qquad
  s_k = \sum_{q \in \mathcal{C}_k} \hat{H}_{tq} ,
  \label{eq:branch}
\end{equation}
ranked by $s_k$ descending. We write $\mathcal{C}$ for the set of survivors,
$\mu_{\mathcal{C}_k}(\hat{H}_t)$ for $\mu_k$, and $\mu(\hat{H}_t)$ for the centroid
pooled over every component, which equals $\mu_k$ when $|\mathcal{C}| = 1$. The weakest is
\begin{equation}
  \mathcal{C}_\star = \arg\min_{\mathcal{C}_k \in \mathcal{C}}
    \sum_{q \in \mathcal{C}_k} \hat{H}_{tq} ,
  \label{eq:weakest}
\end{equation}
the component whose summed predicted gain is smallest.

\subsection{Single Component}
Thresholding $\hat{H}_t$ often leaves one angular component. Its
intensity-weighted centroid $g_t = \mu(\hat{H}_t)$ of Eq.~\eqref{eq:branch} is issued as the
goal, $\Phi^{-1}(g_t \mid x)$, and reached by A* (Sec.~\ref{sec:planner}). This is the
default mode. Fig.~\ref{fig:goalrule}(a)--(d) shows why the two simpler
rules fail. The global maximum $\arg\max(\hat{H}_t)$ sits deep
inside a room, and pooling every component into one centroid
$\mu(\hat{H}_t)$ puts the goal almost on the robot, since
opposing lobes cancel. Our local planner's goal distance is the only one far
enough to be worth traveling, and near enough to explore the room completely.

\subsection{Multiple Components}
The three modes together are the whole policy:
\begin{equation}
  g_t =
  \begin{cases}
    \displaystyle\arg\min_{z \,\in\, \mathcal{B}_{\text{act}}
      \cup \mathcal{F}} d_{A^\star}(p, z) & |\mathcal{C}| = 0 \text{ or } g_t \text{ invalid},\\[10pt]
    \mu_{\mathcal{C}_g}(\hat{H}_t) & |\mathcal{C}| = 1,\ \text{no lock},\\[6pt]
    \mathcal{G}\!\left(\mathcal{C}, \mathcal{N}, \mathcal{B},
      \mathcal{F}\right) & \text{otherwise},
  \end{cases}
  \label{eq:policy}
\end{equation}
with $\mathcal{G}$ the global planner of
Sec.~\ref{sec:junction} acting on the components $\mathcal{C}$, junction nodes
$\mathcal{N}$, branches $\mathcal{B}$ and frontiers $\mathcal{F}$, all defined
there. The first case is the frontier fallback of Sec.~\ref{sec:fallback},
with $\mathcal{B}_{\text{act}}$ and $d_{A^\star}$ as in Eq.~\eqref{eq:branchfrontier},
reached whenever the window offers no valid goal, and is the only one that looks
outside it. The second is the local planner acting on a single unlocked
component. The third covers everything else, and is where junctions are
registered and the lock is set. The first case returns a world point, the
other two a window pixel that Eq.~\eqref{eq:window} maps to the world.

When several components survive, the pixels are partitioned by bearing
and each component scored by its predicted mass. The robot commits to
the \emph{weakest} for
the reason given in Sec.~\ref{sec:branch_order}. Writing
$\mathcal{C}_g$ for the component the goal is drawn from, a registered
junction sets $\mathcal{C}_g = \mathcal{C}_\star$ and an unverified
reading the strongest, so $g_t = \mu_{\mathcal{C}_g}(\hat{H}_t)$ either way; the
commitment holds until the branch is consumed.

Supervision covers only the 2.5~m goal ring, so the effective horizon
is that radius regardless of the 20~m window.
Fig.~\ref{fig:goalrule}(e)--(h) shows the consequence: coverage stalls at
89.9\% and the predicted field collapses from
$\max \Delta\rho = 2.1 \times 10^{-1}$ to $3.8 \times 10^{-4}$, after
which the policy plans goal after goal without moving though reachable
space remains. Recovery needs a target outside the window, which only the
global planner can supply.

\section{Global Planner}
\label{sec:junction}

The local planner has no memory of what it has committed to. The global
planner supplies it, turning multi-peaked structure in
$\hat{H}_t$ into persistent, rankable branches.

\subsection{N-Polygon Verification}
A single noisy prediction should not register a junction. The detector
is therefore evaluated at the current pose and at $N_v = 10$ virtual
poses spaced evenly, with laser-scan turned off, on a circle of radius $r_v = 0.5$~m about it,
anchored to the robot's heading. Poses inside obstacles are dropped, the
rest predicted as one batch, and a pose verifies when its field is
multi-peaked. Writing $\mathcal{C}(x)$ for the components of Eq.~\eqref{eq:assign} at
pose $x$, one per peak since the gates are not applied there, and
$\mathcal{P}$ for the poses kept, a junction registers iff
\begin{equation}
  \bigl|\{\, x \in \mathcal{P} : |\mathcal{C}(x)| > 1 \,\}\bigr| \ge N_c = 5
\end{equation}
with its node $n$ placed at the mean $p_n$ of those poses and added to $\mathcal{N}$. A reading that fails this test
registers no node, and the robot takes the strongest
component since the weakest-first applies only at verified junctions. The mask is frozen
across the batch, so consensus measures the stability of the structure
rather than the effect of new observations. Branch estimates merge by
angle about the node, joining a cluster when their bearings differ by
less than $\Delta\theta = 30^\circ$ and discarding clusters of fewer than
two, since the poses span 1~m and the same corridor scatters metrically
while its bearings agree.

\subsection{Junction State Management}
A node $n = (p_n, \mathcal{B}_n)$ keeps its centroid $p_n$, a locked heading
$\psi^\star$, and its ranked branches $\mathcal{B}_n$ with visited flags;
$\mathcal{B} = \bigcup_n \mathcal{B}_n$ collects the branches of all nodes.
Within $d_{\text{lock}} = 3.0$~m the robot
locks onto an unvisited branch; $\psi^\star$ persists across cycles,
preventing repeated U-turns. A node with no unvisited branch is passed
through.

\subsection{Arbitration and Navigation}
\label{sec:planner}

\begin{figure}[!t]
  \centering
  \includegraphics[width=\columnwidth]{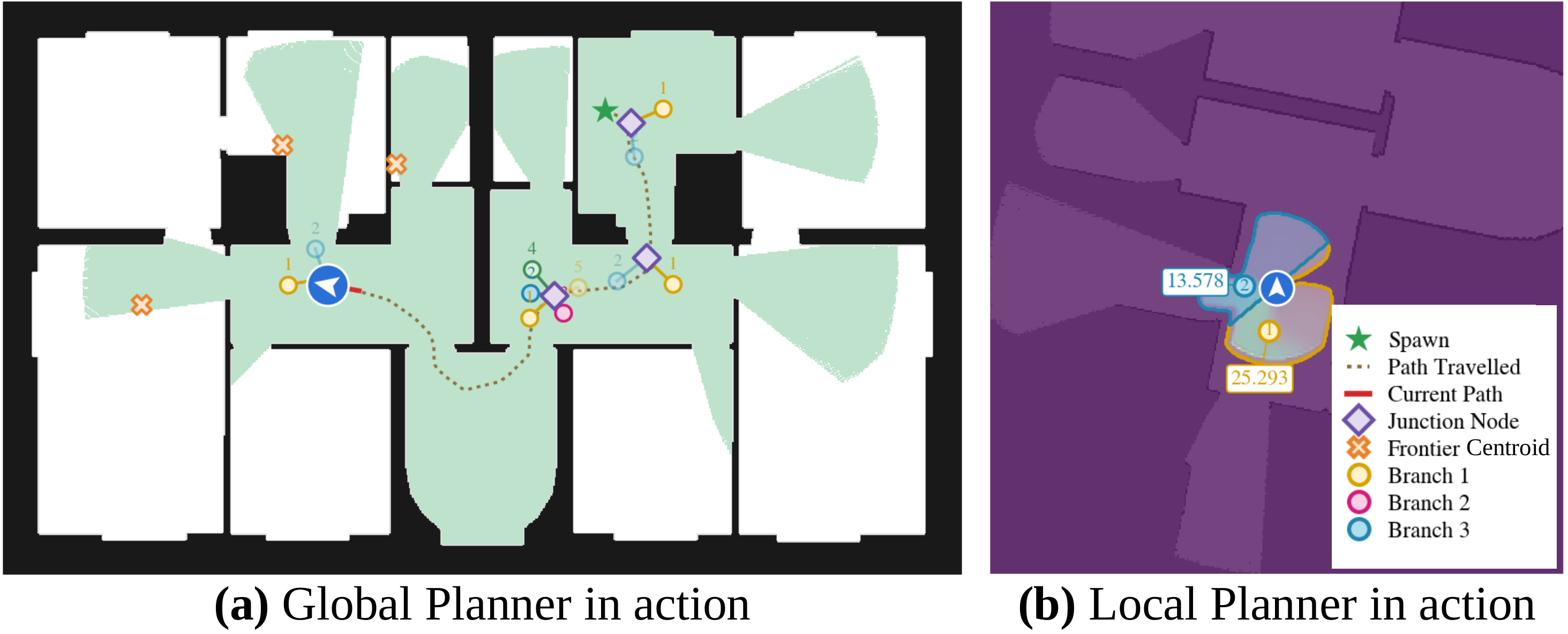}
  \caption{\methodname in action. Global view on the left shows detected junctions, all branches and frontier centroids. The local window on the right shows their components.}
  \label{fig:inaction}
  \vspace{5pt}%
\end{figure}

\begin{algorithm}[!t]
\caption{\methodname exploration policy. Symbols as in
  Secs.~\ref{sec:local_planner}--\ref{sec:junction};
  $d_{\text{lock}} {=} 3.0$\,m, $N_c {=} 5$, $\rho^\star {=} 0.99$.}
\label{alg:intelx}
\begin{algorithmic}[1]
\REQUIRE predictor $f_\theta$, map $M$, target $\rho^\star$
\STATE $\mathcal{N} \gets \emptyset$;\; $\psi^\star, g_t \gets$ undefined
\WHILE{$\rho_t < \rho^\star$}
  \STATE $\mathcal{C} \gets \Gamma\big(f_\theta(\Phi(M,E_t,x))\big)$
  \STATE $\psi^\star \gets$ undefined if $x$ left its node or its branch
         left $\mathcal{B}_{\text{act}}$
  \IF[no re-detection]{$\exists\, n \in \mathcal{N}$ within $d_{\text{lock}}$}
     \STATE \textbf{if} $\psi^\star$ undefined \textbf{then}
            $\psi^\star \gets$ bearing to the weakest active branch
            of $n$ in $\mathcal{B}_{\text{act}}$, if one exists
     \STATE $g_t \gets \mu_{\mathcal{C}_g}$, $\mathcal{C}_g = \arg\max_{\mathcal{C}_k \in \mathcal{C}} s_k$,
            within $45^\circ$ of $\psi^\star$ if any
  \ELSIF{$|\mathcal{C}| > 1$ \textbf{and} $\ge N_c$ of the $11$ poses
         see $|\mathcal{C}| > 1$}
     \STATE register $n$;\;
            $\mathcal{C}_\star \gets \arg\min_{\mathcal{C}_k \in \mathcal{C}} s_k$
     \STATE $g_t \gets \mu_{\mathcal{C}_\star}$;\;
            $\psi^\star \gets$ bearing to $g_t$
  \ELSE
     \STATE $g_t \gets \mu_{\mathcal{C}_g}$, $\mathcal{C}_g = \arg\max_{\mathcal{C}_k \in \mathcal{C}} s_k$
  \ENDIF
  \STATE \textbf{if} $|\mathcal{C}| = 0$ \textbf{or} $g_t$ invalid
         \textbf{then} $g_t \gets$ nearest
         $\mathcal{B}_{\text{act}} \cup \mathcal{F}$ by $d_{A^\star}$
  \STATE A$^\star$ to $g_t$, through $\Phi^{-1}(g_t \mid x)$ when $g_t$ is a
         window pixel
\ENDWHILE
\end{algorithmic}
\end{algorithm}

Fig.~\ref{fig:inaction} shows the global and local views during a run. Goals are reached by A* with line-of-sight pruning on the simulator's full occupancy map, as for every baseline. Exploration ends at
$\rho_t \ge \rho^\star$.

\subsection{Branch Ordering}
\label{sec:branch_order}
Branch strength predicts what lies beyond: a weak branch terminates in a
room or dead end, while a strong one opens onto a corridor. Deferring a dead
end costs a return trip across whatever distance has since been
traveled, while a corridor stays reachable since it leads onward.
Weakest-first therefore buys a short detour now against a long return
later. Within a branch the order reverses, the local planner taking the
strongest component inside the lock's $\pm 45^\circ$ tolerance.

\subsection{Guards and Frontier Fallback}
\label{sec:fallback}
Candidates are considered in the order of Alg.~\ref{alg:intelx}: an
active lock first, then the strongest component, then the raw maximum if
the field still exceeds $\tau_c = 5 \times 10^{-4}$, then the previous
goal.
A candidate $g$ with world point $w = \Phi^{-1}(g \mid x)$ is accepted
only if it lies at least $\delta = 0.75$~m from the window center, on a
free cell inside the map, and within $\theta_u = 110^\circ$ of the
robot's heading, which rejects goals the robot already occupies and
near-reversals. On failure it hands off to a frontier, each frontier $f$ claiming the
branch reaching it most cheaply among its three nearest branches
$\mathcal{B}_3(f)$,
\begin{equation}
  \begin{aligned}
    b^\star(f) &= \argmin_{b \in \mathcal{B}_3(f)} d_{A^\star}(b, f), \\
    \mathcal{B}_{\text{act}} &= \mathcal{A}(\mathcal{B}, \mathcal{F}, d_{A^\star})
      = \{\, b^\star(f) : f \in \mathcal{F} \,\},
  \end{aligned}
  \label{eq:branchfrontier}
\end{equation}
with $d_{A^\star}$ the true A* length, unreachable candidates discarded rather
than scored by A* distance. New frontiers $\mathcal{F}_{new}$ join $\mathcal{F}$ each cycle
and the branches they claim form the active set
$\mathcal{B}_{\text{act}}$. The robot drives to the nearest
frontier, directly when that is no longer than routing via its branch.

\section{Experiments}
\label{sec:experiments}

\begin{figure*}[!t]
  \centering
  \includegraphics[width=\textwidth]{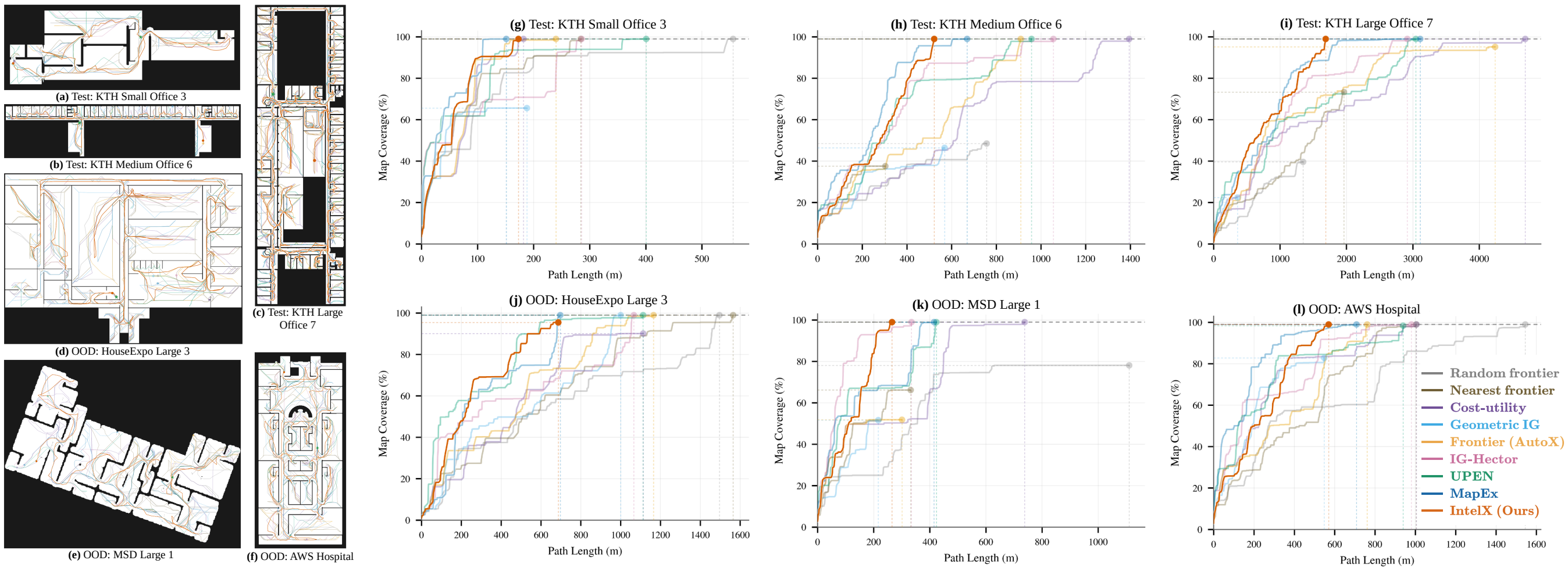}
  \caption{(a)--(f) trajectories from a shared spawn (green star) to each
           method's endpoint (filled circle); (g)--(l) coverage against
           distance, ending at 99\%.}
  \label{fig:runs}
\end{figure*}

\begin{table}[!t]
\centering
\vspace{5.5pt}%
\caption{Exploration performance on KTH Test maps, 20 trials per map. $P_{99}$ over runs
         reaching $\rho^\star$ only. Bold: best per map and column.}
\label{tab:benchmark}
\scriptsize
\setlength{\tabcolsep}{0pt}
\renewcommand{\arraystretch}{0.95}
\begin{tabular*}{\columnwidth}{@{\extracolsep{\fill}}l r@{\extracolsep{0pt}\hspace{1.5pt}}l@{\extracolsep{\fill}} r@{\extracolsep{0pt}\hspace{1.5pt}}l@{\extracolsep{\fill}} r@{\extracolsep{0pt}\hspace{1.5pt}}l@{\extracolsep{\fill}} r@{\extracolsep{0pt}\hspace{1.5pt}}l@{}}
\toprule
Method &
\multicolumn{2}{c}{\thead{$P_{99}$\\{}[m] $\downarrow$}} &
\multicolumn{2}{c}{\thead{$\rho$\\{}[\%] $\uparrow$}} &
\multicolumn{2}{c}{\thead{$\eta_d$\\{}[m$^2$/m] $\uparrow$}} &
\multicolumn{2}{c}{\thead{$\eta_t$\\{}[m$^2$/s] $\uparrow$}} \\
\midrule
\multicolumn{9}{@{}l}{\textit{Small Office 3} (667\,m\textsuperscript{2})} \\
Random frontier \cite{yamauchi1997frontier}
  & 478.1 & {\tiny$\pm$234.3} & 91.6 & {\tiny$\pm$4.8} & 1.45 & {\tiny$\pm$0.91} & 0.67 & {\tiny$\pm$0.45} \\
Nearest frontier \cite{yamauchi1997frontier}
  & 253.7 & {\tiny$\pm$38.9} & 98.0 & {\tiny$\pm$2.4} & 3.11 & {\tiny$\pm$1.55} & 1.05 & {\tiny$\pm$0.29} \\
Cost-utility \cite{gonzalezbanos2002nbv}
  & 208.8 & {\tiny$\pm$27.8} & 95.6 & {\tiny$\pm$3.4} & 3.29 & {\tiny$\pm$1.25} & 1.31 & {\tiny$\pm$0.43} \\
Geometric IG \cite{stachniss2005infogain}
  & 199.0 & {\tiny$\pm$16.0} & 95.1 & {\tiny$\pm$3.3} & 2.97 & {\tiny$\pm$0.55} & 1.30 & {\tiny$\pm$0.29} \\
Frontier (AutoX) \cite{yamauchi1997frontier,allu2026semanticmapping}
  & 234.2 & {\tiny$\pm$12.6} & \textbf{99.0} & \textbf{{\tiny$\pm$0.0}} & 2.83 & {\tiny$\pm$0.15} & 1.37 & {\tiny$\pm$0.13} \\
IG-Hector \cite{learnedmappred2019icra}
  & 250.0 & {\tiny$\pm$51.3} & \textbf{99.0} & \textbf{{\tiny$\pm$0.0}} & 2.75 & {\tiny$\pm$0.67} & 1.38 & {\tiny$\pm$0.31} \\
UPEN \cite{occupancypred2022arxiv}
  & 251.2 & {\tiny$\pm$61.9} & \textbf{99.0} & \textbf{{\tiny$\pm$0.0}} & 2.72 & {\tiny$\pm$1.53} & 1.29 & {\tiny$\pm$0.79} \\
MapEx \cite{mapex2025icra}
  & \textbf{152.4} & \textbf{{\tiny$\pm$8.3}} & 95.1 & {\tiny$\pm$2.9} & \textbf{ 4.28} & \textbf{{\tiny$\pm$0.42}} & 1.38 & {\tiny$\pm$1.13} \\
\fullrow{intelxrow}{\columnwidth}\textbf{\methodname (ours)}
  & 155.7 & {\tiny$\pm$22.0} & \textbf{99.0} & \textbf{{\tiny$\pm$0.0}} & 4.10 & {\tiny$\pm$0.61} & \textbf{1.89} & \textbf{{\tiny$\pm$0.12}} \\[-0.8pt]
\midrule
\multicolumn{9}{@{}l}{\textit{Medium Office 6} (2961\,m\textsuperscript{2})} \\
Random frontier \cite{yamauchi1997frontier}
  & 1696.2 & {\tiny$\pm$336.8} & 82.4 & {\tiny$\pm$8.9} & 1.78 & {\tiny$\pm$1.07} & 0.46 & {\tiny$\pm$0.09} \\
Nearest frontier \cite{yamauchi1997frontier}
  & 1124.8 & {\tiny$\pm$269.3} & 81.6 & {\tiny$\pm$6.6} & 2.83 & {\tiny$\pm$1.21} & 0.64 & {\tiny$\pm$0.21} \\
Cost-utility \cite{gonzalezbanos2002nbv}
  & 1236.0 & {\tiny$\pm$225.0} & 90.3 & {\tiny$\pm$5.6} & 2.63 & {\tiny$\pm$0.60} & 0.55 & {\tiny$\pm$0.16} \\
Geometric IG \cite{stachniss2005infogain}
  & 992.9 & {\tiny$\pm$156.4} & 87.7 & {\tiny$\pm$12.8} & 2.96 & {\tiny$\pm$0.46} & 0.68 & {\tiny$\pm$0.21} \\
Frontier (AutoX) \cite{yamauchi1997frontier,allu2026semanticmapping}
  & 981.8 & {\tiny$\pm$102.2} & 94.2 & {\tiny$\pm$4.3} & 2.67 & {\tiny$\pm$0.56} & 0.89 & {\tiny$\pm$0.28} \\
IG-Hector \cite{learnedmappred2019icra}
  & 1044.0 & {\tiny$\pm$221.6} & \textbf{99.0} & \textbf{{\tiny$\pm$0.0}} & 2.95 & {\tiny$\pm$0.83} & 0.77 & {\tiny$\pm$0.25} \\
UPEN \cite{occupancypred2022arxiv}
  & 863.5 & {\tiny$\pm$134.0} & \textbf{99.0} & \textbf{{\tiny$\pm$0.0}} & 3.47 & {\tiny$\pm$0.58} & 1.30 & {\tiny$\pm$0.28} \\
MapEx \cite{mapex2025icra}
  & 687.5 & {\tiny$\pm$55.7} & \textbf{99.0} & \textbf{{\tiny$\pm$0.0}} & 4.29 & {\tiny$\pm$0.36} & 1.20 & {\tiny$\pm$0.12} \\
\fullrow{intelxrow}{\columnwidth}\textbf{\methodname (ours)}
  & \textbf{546.3} & \textbf{{\tiny$\pm$34.2}} & \textbf{99.0} & \textbf{{\tiny$\pm$0.0}} & \textbf{5.19} & \textbf{{\tiny$\pm$0.55}} & \textbf{2.18} & \textbf{{\tiny$\pm$0.29}} \\[-0.8pt]
\midrule
\multicolumn{9}{@{}l}{\textit{Large Office 7} (7669\,m\textsuperscript{2})} \\
Random frontier \cite{yamauchi1997frontier}
  & 5547.7 & {\tiny$\pm$1653.6} & 71.9 & {\tiny$\pm$13.9} & 1.39 & {\tiny$\pm$0.69} & 0.70 & {\tiny$\pm$0.21} \\
Nearest frontier \cite{yamauchi1997frontier}
  & 3523.6 & {\tiny$\pm$756.1} & 73.2 & {\tiny$\pm$12.6} & 2.21 & {\tiny$\pm$1.79} & 0.83 & {\tiny$\pm$0.64} \\
Cost-utility \cite{gonzalezbanos2002nbv}
  & 3633.4 & {\tiny$\pm$433.1} & 85.2 & {\tiny$\pm$10.9} & 2.15 & {\tiny$\pm$0.39} & 0.62 & {\tiny$\pm$0.15} \\
Geometric IG \cite{stachniss2005infogain}
  & 3393.8 & {\tiny$\pm$261.2} & 82.9 & {\tiny$\pm$12.8} & 2.32 & {\tiny$\pm$0.63} & 0.96 & {\tiny$\pm$0.33} \\
Frontier (AutoX) \cite{yamauchi1997frontier,allu2026semanticmapping}
  & 3102.2 & {\tiny$\pm$253.2} & 89.6 & {\tiny$\pm$8.5} & 2.56 & {\tiny$\pm$0.55} & 1.17 & {\tiny$\pm$0.27} \\
IG-Hector \cite{learnedmappred2019icra}
  & 3004.1 & {\tiny$\pm$611.7} & \textbf{99.0} & \textbf{{\tiny$\pm$0.0}} & 2.61 & {\tiny$\pm$0.48} & 0.80 & {\tiny$\pm$0.16} \\
UPEN \cite{occupancypred2022arxiv}
  & 2812.4 & {\tiny$\pm$155.6} & \textbf{99.0} & \textbf{{\tiny$\pm$0.0}} & 2.71 & {\tiny$\pm$0.15} & 1.05 & {\tiny$\pm$0.06} \\
MapEx \cite{mapex2025icra}
  & 3080.7 & {\tiny$\pm$161.8} & \textbf{99.0} & \textbf{{\tiny$\pm$0.0}} & 2.47 & {\tiny$\pm$0.13} & 0.73 & {\tiny$\pm$0.05} \\
\fullrow{intelxrow}{\columnwidth}\textbf{\methodname (ours)}
  & \textbf{1771.0} & \textbf{{\tiny$\pm$115.0}} & \textbf{99.0} & \textbf{{\tiny$\pm$0.0}} & \textbf{4.37} & \textbf{{\tiny$\pm$0.28}} & \textbf{1.52} & \textbf{{\tiny$\pm$0.24}} \\[-0.8pt]
\bottomrule
\end{tabular*}
\end{table}

\begin{table*}[!t]
  \centering
  \caption{Out-of-distribution corpora, 10 trials per map; primed metrics are per-map ratios to the best, averaged.}
  \label{tab:relative}
  \scriptsize
  \setlength{\tabcolsep}{0pt}
  \renewcommand{\arraystretch}{0.88}
  \begin{tabular*}{\textwidth}{@{\extracolsep{\fill}}ll r@{\extracolsep{0pt}\hspace{1.5pt}}l@{\extracolsep{\fill}}r@{\extracolsep{0pt}\hspace{1.5pt}}l@{\extracolsep{\fill}}r@{\extracolsep{0pt}\hspace{1.5pt}}l@{\extracolsep{\fill}}r@{\extracolsep{0pt}\hspace{1.5pt}}l@{\extracolsep{\fill}}r@{\extracolsep{0pt}\hspace{1.5pt}}l@{\extracolsep{\fill}}r@{\extracolsep{0pt}\hspace{1.5pt}}l@{\extracolsep{\fill}}r@{\extracolsep{0pt}\hspace{1.5pt}}l@{}}
    \toprule
    & & \multicolumn{6}{c}{Path length, relative $\downarrow$}
        & \multicolumn{4}{c}{Completion}
        & \multicolumn{4}{c}{Efficiency} \\
    \cmidrule(lr){3-8} \cmidrule(lr){9-12} \cmidrule(lr){13-16}
    Corpus & Method &
    \multicolumn{2}{c}{\thead{$P^{\prime}_{99}$\\$\downarrow$}} &
    \multicolumn{2}{c}{\thead{$P^{\prime}_{95}$\\$\downarrow$}} &
    \multicolumn{2}{c}{\thead{$P^{\prime}_{90}$\\$\downarrow$}} &
    \multicolumn{2}{c}{\thead{$\rho$\\{}[\%] $\uparrow$}} &
    \multicolumn{2}{c}{\thead{AUC\\$\uparrow$}} &
    \multicolumn{2}{c}{\thead{$\eta_d$\\{}[m$^2$/m] $\uparrow$}} &
    \multicolumn{2}{c}{\thead{$\eta_t$\\{}[m$^2$/s] $\uparrow$}} \\
    \midrule
    HouseExpo (9 maps) & Random frontier \cite{yamauchi1997frontier}
      & 5.96 & {\tiny$\pm$3.44} & 5.39 & {\tiny$\pm$3.68} & 5.54 & {\tiny$\pm$4.10} & 85.2 & {\tiny$\pm$8.1} & 0.730 & {\tiny$\pm$0.253} & 1.88 & {\tiny$\pm$1.20} & 0.70 & {\tiny$\pm$0.50} \\
     & Nearest frontier \cite{yamauchi1997frontier}
      & 5.67 & {\tiny$\pm$3.33} & 5.87 & {\tiny$\pm$3.73} & 6.20 & {\tiny$\pm$4.03} & 83.7 & {\tiny$\pm$7.7} & 0.771 & {\tiny$\pm$0.255} & 2.31 & {\tiny$\pm$0.69} & 0.88 & {\tiny$\pm$0.31} \\
     & Cost-utility \cite{gonzalezbanos2002nbv}
      & 6.62 & {\tiny$\pm$1.89} & 7.13 & {\tiny$\pm$2.27} & 6.03 & {\tiny$\pm$3.63} & 93.6 & {\tiny$\pm$3.7} & 0.841 & {\tiny$\pm$0.082} & 1.84 & {\tiny$\pm$0.34} & 0.54 & {\tiny$\pm$0.16} \\
     & Geometric IG \cite{stachniss2005infogain}
      & 5.53 & {\tiny$\pm$3.52} & 4.34 & {\tiny$\pm$3.40} & 4.67 & {\tiny$\pm$3.85} & 87.9 & {\tiny$\pm$5.4} & 0.825 & {\tiny$\pm$0.187} & 2.17 & {\tiny$\pm$0.34} & 0.77 & {\tiny$\pm$0.14} \\
     & Frontier (AutoX) \cite{yamauchi1997frontier,allu2026semanticmapping}
      & 4.01 & {\tiny$\pm$2.92} & 3.99 & {\tiny$\pm$3.05} & 4.07 & {\tiny$\pm$3.25} & 93.4 & {\tiny$\pm$6.2} & 0.837 & {\tiny$\pm$0.188} & 2.12 & {\tiny$\pm$0.31} & 0.86 & {\tiny$\pm$0.16} \\
     & IG-Hector \cite{learnedmappred2019icra}
      & 2.16 & {\tiny$\pm$0.55} & 2.23 & {\tiny$\pm$0.58} & 2.07 & {\tiny$\pm$0.52} & \textbf{99.0} & \textbf{{\tiny$\pm$0.0}} & 0.900 & {\tiny$\pm$0.007} & 1.86 & {\tiny$\pm$0.41} & 0.70 & {\tiny$\pm$0.18} \\
     & UPEN \cite{occupancypred2022arxiv}
      & 2.66 & {\tiny$\pm$1.79} & 2.29 & {\tiny$\pm$1.41} & 2.37 & {\tiny$\pm$1.39} & \textbf{99.0} & \textbf{{\tiny$\pm$0.0}} & 0.919 & {\tiny$\pm$0.113} & 1.84 & {\tiny$\pm$0.88} & 0.74 & {\tiny$\pm$0.41} \\
     & MapEx \cite{mapex2025icra}
      & 1.14 & {\tiny$\pm$0.03} & 1.08 & {\tiny$\pm$0.06} & \textbf{1.04} & \textbf{{\tiny$\pm$0.11}} & \textbf{99.0} & \textbf{{\tiny$\pm$0.0}} & 0.938 & {\tiny$\pm$0.010} & 3.73 & {\tiny$\pm$0.48} & 1.52 & {\tiny$\pm$0.22} \\
     \methodrow{15} & \textbf{\methodname (ours)}
      & \textbf{1.03} & \textbf{{\tiny$\pm$0.05}} & \textbf{1.05} & \textbf{{\tiny$\pm$0.06}} & 1.09 & {\tiny$\pm$0.11} & 97.2 & {\tiny$\pm$1.2} & \textbf{0.946} & \textbf{{\tiny$\pm$0.006}} & \textbf{3.80} & \textbf{{\tiny$\pm$0.43}} & \textbf{1.69} & \textbf{{\tiny$\pm$0.20}} \\[-0.9pt]
    \midrule
    MSD (9 maps) & Random frontier \cite{yamauchi1997frontier}
      & 6.08 & {\tiny$\pm$5.13} & 5.57 & {\tiny$\pm$4.05} & 4.61 & {\tiny$\pm$3.68} & 81.6 & {\tiny$\pm$8.9} & 0.763 & {\tiny$\pm$0.140} & 1.47 & {\tiny$\pm$0.21} & 0.53 & {\tiny$\pm$0.11} \\
     & Nearest frontier \cite{yamauchi1997frontier}
      & 2.27 & {\tiny$\pm$1.67} & 2.30 & {\tiny$\pm$1.78} & 2.64 & {\tiny$\pm$1.21} & 84.8 & {\tiny$\pm$7.4} & 0.798 & {\tiny$\pm$0.116} & 1.77 & {\tiny$\pm$0.38} & 0.61 & {\tiny$\pm$0.16} \\
     & Cost-utility \cite{gonzalezbanos2002nbv}
      & 4.15 & {\tiny$\pm$1.81} & 3.52 & {\tiny$\pm$2.15} & 3.65 & {\tiny$\pm$2.05} & 82.7 & {\tiny$\pm$8.2} & 0.833 & {\tiny$\pm$0.207} & 1.74 & {\tiny$\pm$0.60} & 0.55 & {\tiny$\pm$0.26} \\
     & Geometric IG \cite{stachniss2005infogain}
      & 5.27 & {\tiny$\pm$1.67} & 4.64 & {\tiny$\pm$2.83} & 4.16 & {\tiny$\pm$4.32} & 86.1 & {\tiny$\pm$6.4} & 0.805 & {\tiny$\pm$0.111} & 2.07 & {\tiny$\pm$0.55} & 0.67 & {\tiny$\pm$0.21} \\
     & Frontier (AutoX) \cite{yamauchi1997frontier,allu2026semanticmapping}
      & 1.57 & {\tiny$\pm$0.67} & 1.71 & {\tiny$\pm$0.78} & 1.84 & {\tiny$\pm$1.21} & 87.8 & {\tiny$\pm$8.1} & 0.868 & {\tiny$\pm$0.110} & 2.09 & {\tiny$\pm$0.73} & 0.74 & {\tiny$\pm$0.26} \\
     & IG-Hector \cite{learnedmappred2019icra}
      & 1.27 & {\tiny$\pm$0.21} & 1.41 & {\tiny$\pm$0.48} & 1.67 & {\tiny$\pm$0.78} & \textbf{99.0} & \textbf{{\tiny$\pm$0.0}} & \textbf{0.969} & \textbf{{\tiny$\pm$0.008}} & 2.87 & {\tiny$\pm$0.32} & 1.20 & {\tiny$\pm$0.13} \\
     & UPEN \cite{occupancypred2022arxiv}
      & 1.94 & {\tiny$\pm$0.41} & 1.43 & {\tiny$\pm$0.38} & 1.75 & {\tiny$\pm$0.88} & \textbf{99.0} & \textbf{{\tiny$\pm$0.0}} & 0.955 & {\tiny$\pm$0.006} & 1.94 & {\tiny$\pm$0.53} & 0.83 & {\tiny$\pm$0.23} \\
     & MapEx \cite{mapex2025icra}
      & 1.24 & {\tiny$\pm$0.18} & 1.32 & {\tiny$\pm$0.33} & 1.68 & {\tiny$\pm$0.69} & \textbf{99.0} & \textbf{{\tiny$\pm$0.0}} & 0.967 & {\tiny$\pm$0.005} & 2.92 & {\tiny$\pm$0.34} & 1.23 & {\tiny$\pm$0.15} \\
     \methodrow{15} & \textbf{\methodname (ours)}
      & \textbf{1.07} & \textbf{{\tiny$\pm$0.12}} & \textbf{1.17} & \textbf{{\tiny$\pm$0.17}} & \textbf{1.45} & \textbf{{\tiny$\pm$0.26}} & \textbf{99.0} & \textbf{{\tiny$\pm$0.0}} & 0.968 & {\tiny$\pm$0.004} & \textbf{3.58} & \textbf{{\tiny$\pm$0.33}} & \textbf{2.09} & \textbf{{\tiny$\pm$0.38}} \\[-0.9pt]
    \midrule
    AWS RoboMaker (1 map) & Random frontier \cite{yamauchi1997frontier}
      & 4.79 & {\tiny$\pm$3.14} & 6.18 & {\tiny$\pm$4.84} & 7.52 & {\tiny$\pm$6.36} & 80.8 & {\tiny$\pm$9.6} & 0.745 & {\tiny$\pm$0.236} & 1.72 & {\tiny$\pm$0.41} & 0.64 & {\tiny$\pm$0.12} \\
     & Nearest frontier \cite{yamauchi1997frontier}
      & 1.65 & {\tiny$\pm$0.21} & 1.98 & {\tiny$\pm$0.26} & 2.07 & {\tiny$\pm$0.43} & \textbf{99.0} & \textbf{{\tiny$\pm$0.1}} & 0.921 & {\tiny$\pm$0.015} & 2.17 & {\tiny$\pm$0.14} & 0.86 & {\tiny$\pm$0.08} \\
     & Cost-utility \cite{gonzalezbanos2002nbv}
      & 3.11 & {\tiny$\pm$2.24} & 4.17 & {\tiny$\pm$4.41} & 4.75 & {\tiny$\pm$6.09} & 95.9 & {\tiny$\pm$3.1} & 0.907 & {\tiny$\pm$0.061} & 2.26 & {\tiny$\pm$0.76} & 0.83 & {\tiny$\pm$0.24} \\
     & Geometric IG \cite{stachniss2005infogain}
      & 5.69 & {\tiny$\pm$2.55} & 3.84 & {\tiny$\pm$4.53} & 4.49 & {\tiny$\pm$5.87} & 95.1 & {\tiny$\pm$2.9} & 0.900 & {\tiny$\pm$0.055} & 2.27 & {\tiny$\pm$0.56} & 0.84 & {\tiny$\pm$0.16} \\
     & Frontier (AutoX) \cite{yamauchi1997frontier,allu2026semanticmapping}
      & 1.59 & {\tiny$\pm$0.19} & 1.62 & {\tiny$\pm$0.52} & 1.81 & {\tiny$\pm$0.62} & \textbf{99.0} & \textbf{{\tiny$\pm$0.0}} & 0.933 & {\tiny$\pm$0.013} & 2.27 & {\tiny$\pm$0.32} & 0.97 & {\tiny$\pm$0.16} \\
     & IG-Hector \cite{learnedmappred2019icra}
      & 1.70 & {\tiny$\pm$0.15} & 1.70 & {\tiny$\pm$0.25} & 1.56 & {\tiny$\pm$0.22} & \textbf{99.0} & \textbf{{\tiny$\pm$0.0}} & 0.944 & {\tiny$\pm$0.005} & 2.10 & {\tiny$\pm$0.09} & 0.90 & {\tiny$\pm$0.04} \\
     & UPEN \cite{occupancypred2022arxiv}
      & 2.91 & {\tiny$\pm$1.28} & 1.65 & {\tiny$\pm$0.48} & 1.77 & {\tiny$\pm$0.61} & 96.8 & {\tiny$\pm$1.3} & 0.946 & {\tiny$\pm$0.011} & 2.43 & {\tiny$\pm$0.26} & 1.09 & {\tiny$\pm$0.12} \\
     & MapEx \cite{mapex2025icra}
      & 1.20 & {\tiny$\pm$0.10} & 1.16 & {\tiny$\pm$0.11} & \textbf{1.07} & \textbf{{\tiny$\pm$0.08}} & \textbf{99.0} & \textbf{{\tiny$\pm$0.0}} & 0.958 & {\tiny$\pm$0.006} & 2.98 & {\tiny$\pm$0.27} & 1.25 & {\tiny$\pm$0.11} \\
     \methodrow{15} & \textbf{\methodname (ours)}
      & \textbf{1.00} & \textbf{{\tiny$\pm$0.00}} & \textbf{1.05} & \textbf{{\tiny$\pm$0.17}} & 1.15 & {\tiny$\pm$0.09} & \textbf{99.0} & \textbf{{\tiny$\pm$0.0}} & \textbf{0.963} & \textbf{{\tiny$\pm$0.002}} & \textbf{3.59} & \textbf{{\tiny$\pm$0.29}} & \textbf{1.87} & \textbf{{\tiny$\pm$0.23}} \\[-0.9pt]
    \bottomrule
  \end{tabular*}
\end{table*}

\subsection{Experimental Setup}

\textbf{Maps:}
We evaluate on three held-out floor-plans, ordered by scale: Small
Office~3, Medium Office~6 and Large Office~7. They span a compact office
floor, a long corridor-and-cell layout and a large multi-room building,
so absolute path lengths differ by roughly an order of magnitude across
the set, as shown in Table~\ref{tab:benchmark}. Table~\ref{tab:relative} reports path lengths
relative to the best method on each map, over the out-of-distribution (OOD)
HouseExpo~\cite{houseexpo2020iros}, Modified Swiss
Dwellings~\cite{msd2024eccv} and AWS RoboMaker
Hospital~\cite{awshospital}
corpora.

\textbf{Protocol:}
Evaluation is paired as each trial draws one spawn by seeded rejection
sampling at 0.45~m clearance and every method runs from that pose, so a
between-method difference is attributable to the policy rather than the
start. The three evaluation maps use 20 trials each and the
out-of-distribution corpora 10 per map. Trials end at $\rho_t \ge \rho^\star$, on frontier
exhaustion, or on a stall guard, recorded separately. The target is $\rho^\star = 0.99$ as the 1~m planner clearance leaves wall-adjacent cells
unobservable and standardization seals isolated fragments. The last
percent is also dominated by long trips to scattered and noisy frontiers, measuring
the tail rather than the exploration. Table~\ref{tab:relative} reports
$P^{\prime}_{90}$, $P^{\prime}_{95}$ and $P^{\prime}_{99}$, so the
comparison does not rest on one threshold.

{\looseness=-1 \spaceskip=2.5pt plus 1.5pt minus 0.8pt
\textbf{Robot configuration:}
\methodname, the geometry-only baselines and Frontier (AutoX) use the robot of
Sec.~\ref{sec:dataset} ($220^\circ$ field of view, 10~m range). The three
prediction-based baselines instead run under their own sensing regime
($360^\circ$, 20~m), the setting their models were trained for, so no result
of theirs can be attributed to a handicapped sensor; it also gives them more
sensing than \methodname. All results in Tables~\ref{tab:benchmark}
and~\ref{tab:relative} use these settings.\par}

\textbf{Metrics:}
Let $L$ be the total path length and $\rho_t$ coverage as in
Eq.~\eqref{eq:coverage}.
$P_k$ is the path length at which coverage first reaches $k\%$, for
$k \in \{90, 95, 99\}$, undefined when a run never reaches $k$; AUC the area under the
coverage-against-path curve over a fixed 5000~m path budget shared by all
methods, normalized to $[0, 1]$, with coverage held at its final value once a
run ends. The two efficiencies are area per
unit of cost, $\eta_d = \rho_T |F| \gamma^2 / L$ per meter
traveled and $\eta_t$ the same per second, with $\gamma$ the resolution,
$T$ the trial duration and $\rho_T$ the final coverage (column $\rho$ of the
tables, in \%). Unlike $P_k$, both are defined for every
run.

\textbf{Baselines:}
We compare against eight methods in three groups. Geometry only:
\textbf{Random} and \textbf{Nearest
frontier}~\cite{yamauchi1997frontier},
\textbf{Cost-utility}~\cite{gonzalezbanos2002nbv} trading gain against
travel cost, and \textbf{Geometric IG}~\cite{stachniss2005infogain}
ranking frontiers by raycast information gain. A deployed reference,
\textbf{Frontier (AutoX)}~\cite{yamauchi1997frontier,
allu2026semanticmapping}. Prediction based:
\textbf{IG-Hector}~\cite{learnedmappred2019icra},
\textbf{UPEN}~\cite{occupancypred2022arxiv} over an ensemble of
occupancy predictions, and \textbf{MapEx}~\cite{mapex2025icra} over
predicted global completions; these three run behind the authors' original service interface. IG-Hector, which originally follows the gradient of an exploration transform, is adapted to return its best frontier as a goal, and a goal that lands on an obstacle is moved to the nearest free cell.

\subsection{Exploration Performance}

Table~\ref{tab:benchmark} reports absolute performance and
Table~\ref{tab:relative} the per-map normalization, which removes the
order-of-magnitude spread in map scale.
Reaching $\rho^\star$ is not the differentiator as IG-Hector, UPEN and
\methodname all attain it on every evaluation map. The cost of reaching
it is varied. Among the methods that complete a map, \methodname takes the
shortest path on all three, by 34\% over Frontier (AutoX) on Small
Office~3, 21\% over MapEx on Medium Office~6 and 37\% over UPEN on
Large Office~7. Five methods stop early, below $\rho^\star$, so raw path length rewards giving up; $\eta_d$ survives this,
and \methodname leads it on the two larger maps at 5.19 and
4.37~m$^2$/m.
MapEx is the closest competitor and the comparison is not uniform over a
run. Below 80\% coverage, it leads \methodname on roughly half the runs,
since predicted completions pay off while large unseen regions remain.
Above 90\%, its curve flattens as the remaining gain falls below its
prediction resolution and \methodname overtakes. The same effect favors
MapEx on smaller maps, where the floor-plan is close to its prediction
horizon and the late phase is short.
Clearing terminating branches first requires retracing them
(Sec.~\ref{sec:branch_order}), so local revisits are the price of not
owing a long return later.

\subsection{Heatmap Prediction Quality}

Table~\ref{tab:prediction} evaluates the predictor independently of the
policy. Multi-peaked angular structure, on which junction detection
depends, occurs in 76\% of samples. Since less than 10\% of window
pixels are non-zero, accuracy is reported over the supervised region
alongside the all-zero predictor. On the 18 training maps \methodname
scores MAE $3.57 \times 10^{-3}$, $\varepsilon_{\text{pk}} = 1.34$~m and
$\alpha_{30} = 67.2\%$, within 3\% of its test-map values.
$\varepsilon_{\text{pk}}$ and $\alpha_{30}$ bound what the planner
consumes more directly than MAE does, the first the error of the field's peak and the second junction detection. Angular structure governs planner behavior independently of pixel-wise accuracy. At
8.1~ms the predictor runs at roughly 120~FPS, unchanged on a
commodity RTX~5080 GPU, so perception is not the bottleneck on either
class of hardware.

\subsection{Qualitative Results}

Fig.~\ref{fig:runs} resolves the aggregates into trajectories. The five
incomplete methods stop in the map interior,
visible as curves flattening below $\rho^\star$; \methodname traverses
the corridor structure and returns to recorded branches, reaching
$\rho^\star$ in 1688~m on Large Office~7 against 2916~m for the
nearest completing baseline. Across all maps, \methodname traverses smoother paths and explores an enclosed room without traversing deep inside it.
Stalls are rarely a planning failure. Most arise in the navigation stack,
where a frontier is blacklisted after a failed approach or A* times out,
leaving reachable space behind. UPEN is the clearest case: its RRT*
planner often fails and falls back to the nearest frontier, which is why
its paths are the longest among completing methods on HouseExpo and MSD (Table~\ref{tab:relative}). A successful extension to OOD corpora is demonstrated in Fig.~\ref{fig:runs} and Table~\ref{tab:relative}. \methodname is not
immune, stalling at 95\% on HouseExpo Large~3 when the frontier it
needed became unreachable under the planner clearance.

\begin{figure}[!t]
  \centering
  \vspace{5pt}%
  \includegraphics[width=\columnwidth]{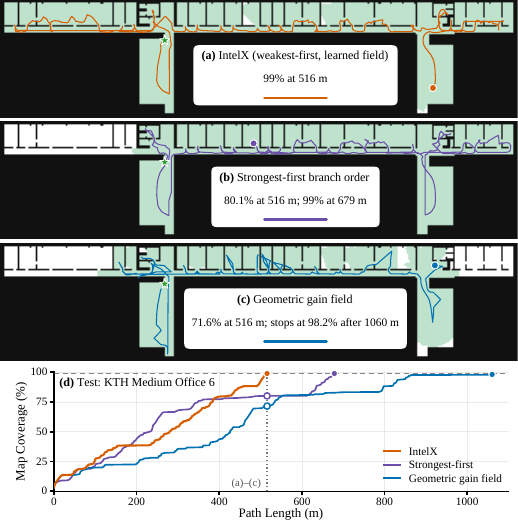}
  \caption{Ablations on Medium Office~6 from a shared spawn (green star).
           (a)--(c) area seen (green) and path at 516~m, where \methodname
           reaches $\rho^\star$; white is unseen, the dot is the robot.
           (d) coverage against distance; open circles mark (a)--(c), filled
           ones where a run reaches $\rho^\star$ (dashed) or stops.}
  \label{fig:ablation}
  \vspace{1pt}%
\end{figure}
\subsection{Ablation Study}
\label{sec:ablations}
\looseness=-1
Fig.~\ref{fig:ablation} changes one component at a time on Medium Office~6,
one run per arm from the same spawn, so it shows each effect's direction; Fig.~\ref{fig:goalrule}(e)--(h) covers the local planner alone.
A strongest-first branch order takes the corridor's long side first and leads
early, 60\% against 43\% at 250~m, but must return for the short side, which
\methodname clears within 155~m, and reaches $\rho^\star$ only at 679~m
(Sec.~\ref{sec:branch_order}); on Small Office~2 the two orders tie. The
geometric gain field, the unexplored free area that one scan from each goal on
the 2.5~m ring would reveal, ray-cast on the full map, replaces the network in
the local planner and in N-polygon verification alike; it ends on frontier
exhaustion at 98.2\% after 1060~m on Medium Office~6 and at 98.9\% on Small
Office~3. The learned field thus captures more than visible area.

\section{Discussion}
\label{sec:discussion}

\textbf{Strengths:}
Coverage gain is a simpler target than unseen geometry. It is a scalar field supervised by a simulation oracle rather than a generative model. The predictor is capable of running at sensor rate on commodity hardware. It can be easily trained on occupancy grids with other robot-specific configurations, confining the sim-to-real gap to
occupancy rendering. The same field supports a
planner that reads structure instead of learning it, identifying the critical junctions consumed by the planner. \methodname therefore improves both its local goal choices and its global route.

\textbf{Limitations:}
The global planner carries a substantial set of tuned thresholds,
bounding how far it transfers without re-tuning. Some noisy junction detections can lead to suboptimal traversals. Coverage gain is a
late advantage: \methodname is level with MapEx until roughly 90\% and wins in the
final approach, leaving early-phase efficiency unexploited. We expect consistent performance when deployed on a real robot.

\textbf{Future Work:}
The global planner is heuristic by design. Learning a policy would let the structure be exploited without
tuned parameters. The local predictor
can be better generalized with the help of other sensor configurations and more varied training data than 18 floor-plans.
Finally, the pipeline remains simulated, and a real-world deployment would further verify \methodname's effectiveness and lead to improvements in the future.

\section{Conclusion}
\label{sec:conclusion}

\methodname casts exploration as coverage gain prediction, learning where new
coverage is available around the robot, and represents the explored map by the
critical junctions read from that prediction. Predicting expected gain over a
robot-frame occupancy window turns goal selection into supervised regression
against a simple simulation oracle, and runs as fast as the sensor rate. Since
the field is read structurally, the resulting planner is interpretable and
remains adaptable to sensor variations with retraining. On the held-out and out-of-distribution maps it reaches 99\% coverage over paths up to 20\% shorter than the closest baselines, and it covers the most area per meter traveled and per second on the two larger floor-plans and all three corpora.

\section*{Acknowledgment}
This work was supported in part by the National Science Foundation (NSF) under
Grant No.~2520553, and the NVIDIA Academic Grant Program Award.

\let\ixThebib\thebibliography
\renewcommand{\thebibliography}[1]{\ixThebib{#1}\setlength{\itemsep}{0.95pt plus 0.5pt}\linepenalty=500 \exhyphenpenalty=10000 }
\bibliographystyle{ieeetr}
{\small
\bibliography{references}
}

\end{document}